\documentclass[conference]{IEEEtran}
\IEEEoverridecommandlockouts
\usepackage{cite}
\usepackage{amsmath,amssymb,amsfonts}
\usepackage{graphicx}
\usepackage{booktabs}
\usepackage{multirow}
\usepackage{xcolor}
\usepackage{tikz}
\usetikzlibrary{arrows.meta,positioning,calc,fit}
\usepackage{pgfplots}
\pgfplotsset{compat=1.17}
\usepgfplotslibrary{groupplots}
\usepackage[hidelinks]{hyperref}
\newif\ifanonimo

\definecolor{cRF}{HTML}{4477AA}   
\definecolor{cXR}{HTML}{CC3311}   
\newcommand{\xor}{X0R}
\newcommand{\sg}{\operatorname{sg}}

\begin{document}

\title{Re-injecting the Normalized Token Embedding\\ Stabilizes Transformer Training at High Learning Rates}

\ifanonimo
\author{\IEEEauthorblockN{Anonymous Authors}}
\else
\author{
\IEEEauthorblockN{Guilherme Dallmann Lima}
\IEEEauthorblockA{\textit{Federal University of Pelotas}\\
Pelotas, Brazil\\
gdlima@inf.ufpel.edu.br}
\and
\IEEEauthorblockN{Ulisses Brisolara Corr\^{e}a}
\IEEEauthorblockA{\textit{Federal University of Pelotas}\\
Pelotas, Brazil\\
ulisses@inf.ufpel.edu.br}
\and
\IEEEauthorblockN{Larissa Astrogildo de Freitas}
\IEEEauthorblockA{\textit{Federal University of Pelotas}\\
Pelotas, Brazil\\
larissa@inf.ufpel.edu.br}
\and
\IEEEauthorblockN{Marilia Rosa Silveira}
\IEEEauthorblockA{\textit{Federal University of Pelotas}\\
Pelotas, Brazil\\
mrsilveira@inf.ufpel.edu.br}
}
\fi

\maketitle

\begin{abstract}
Training Transformers with higher learning rates can shorten training and improve the final loss, but it often triggers loss spikes and divergence. We propose \xor{}, a simple modification that, at the input of every block, adds the token embedding rescaled to the norm of the residual stream through a learned per-layer gate, without changing the residual stream itself. We apply \xor{} on top of value residual learning (ResFormer) and evaluate it in decoder-only language models with 102M to 760M parameters trained on FineWeb-Edu. Across learning-rate sweeps in four width/depth configurations, \xor{} moves the optimal learning rate 1.7--4$\times$ higher and keeps training stable where the baseline degrades: 10 of 33 baseline runs show gradient-norm spikes, against 2 of 38 runs with \xor{}. In the unstable baseline runs, the norm of the residual stream grows by more than an order of magnitude in the middle layers, which does not happen with \xor{}. When the baseline's learning rate is limited by instability, the wider stable range turns into large gains, reaching $-0.29$ nats in a 48-layer narrow model (3 of 3 seeds). When the baseline already trains smoothly at its own optimum, the best losses of both models tie. These results position \xor{} as a stabilizer of the optimization rather than a universal capacity gain, at a throughput cost of 1--5\%.
\end{abstract}


\section{Introduction}

Transformers~\cite{vaswani2017attention} are the standard architecture for language modeling, and their training cost grows quickly with model size. The learning rate is one of the hyperparameters with the largest effect on this cost: higher learning rates make faster progress per step, but they also make training unstable. In practice, unstable runs show sudden spikes in the loss and in the gradient norm~\cite{wortsman2024small}, and some configurations fail to converge~\cite{liu2020understanding}. These instabilities limit the range of usable learning rates, and the learning rate at which models diverge becomes smaller as models grow~\cite{wortsman2024small}.

Several techniques address this problem, such as normalizing queries and keys~\cite{dehghani2023scaling}, adding an auxiliary loss on the output logits~\cite{chowdhery2023palm}, reparameterizing weights~\cite{zhai2023stabilizing}, or rescaling the residual connections and their initialization~\cite{bachlechner2021rezero,wang2022deepnet}. A different line of work changes how information flows across layers, giving each block direct access to early representations~\cite{pagliardini2024denseformer,zhu2025hyper,zhou2024value}. Among these, value residual learning (ResFormer)~\cite{zhou2024value} mixes the attention values of the first layer into those of every later layer, and the ``x0 lambdas'' used in recent open-source training recipes~\cite{jordan2024modded,karpathy2025nanochat} mix the normalized token embedding into the residual stream. These methods are usually evaluated by the loss they reach at a fixed learning rate, and their effect on the range of stable learning rates is rarely measured.

In this work, we propose \xor{} (x$_0$ re-injection), which adds the token embedding $x_0$, rescaled to the norm of the residual stream, to the input that each block reads. The residual stream itself is not changed. We show that the main effect of \xor{} is to widen the range of learning rates in which training is stable. Thus, the contributions of this work are: (i) a simple and cheap re-injection of the normalized embedding that is complementary to value residual learning; (ii) learning-rate sweeps in four width/depth configurations showing that \xor{} moves the optimal learning rate 1.7--4$\times$ higher, nearly removes gradient-norm spikes, and prevents the growth of the residual stream observed in unstable runs; and (iii) an analysis of when this stability turns into a better final loss, namely, when the baseline is limited by instability, as in deep and narrow models, but not when it already trains smoothly at its own optimum.

The following sections describe related works, the proposed method, the experimental protocol, results, limitations, and the conclusion.

\section{Related Works}

\textbf{Access to early representations.} Residual connections~\cite{he2016deep} and the Pre-LN arrangement~\cite{xiong2020layer} are the basis of current Transformers. DenseNet~\cite{huang2017densely} and DenseFormer~\cite{pagliardini2024denseformer} connect each layer to all previous ones, the latter through a learned weighted average of the embeddings and all previous block outputs, which becomes the input of the next block. Hyper-Connections~\cite{zhu2025hyper} replace the single stream with several streams and learned connection weights. ResFormer~\cite{zhou2024value} mixes the values of the first attention layer into the values of every later layer, with fixed or learnable weights, and reports that this alleviates attention concentration. The x0 lambdas of modded-nanogpt~\cite{jordan2024modded} and nanochat~\cite{karpathy2025nanochat} update the stream as $x \leftarrow \lambda_r x + \lambda_0 x_0$ before each block, where $x_0$ is the RMS-normalized token embedding. \xor{} differs from these methods in three aspects: it only changes what each block reads, not the stream; $x_0$ is rescaled to the norm of the stream at each layer; and it is applied together with the value residual, which acts on the attention values.

\textbf{Training stability.} Training instabilities have been associated with the growth of attention logits~\cite{dehghani2023scaling,zhai2023stabilizing}, with the divergence of the output logits~\cite{wortsman2024small}, which the z-loss of PaLM~\cite{chowdhery2023palm} keeps under control, and with the scale of the embeddings and of the sub-layer parameters~\cite{takase2023spike}. Wortsman et al.~\cite{wortsman2024small} show that these instabilities can be reproduced in small models trained with high learning rates, and propose the sensitivity of the final loss to the learning rate as a measure of stability. Other methods control how much each residual branch contributes to the stream: Admin~\cite{liu2020understanding} rescales the shortcut using output variances measured at initialization, ReZero~\cite{bachlechner2021rezero} gates each residual branch with a learned scalar initialized at zero, and DeepNet~\cite{wang2022deepnet} up-weights the shortcut and scales down the initialization of the sub-layers. \xor{} does not constrain the stream or the residual branches; instead, it gives every block a fixed-scale view of the input tokens. We follow the view of~\cite{wortsman2024small} and evaluate each architecture over a grid of learning rates rather than at a single value.

\section{Proposed Method}

\begin{figure}[t]
\centering
\begin{tikzpicture}[font=\footnotesize,
  box/.style={draw, rounded corners=2pt, minimum height=5.5mm, align=center, fill=gray!8},
  op/.style={draw, circle, inner sep=0pt, minimum size=4mm},
  arr/.style={-{Latex[length=1.6mm]}, thick}]
  \node[box] (xl) at (0,0) {$x_l$};
  \node[op] (res) at (0,-3.3) {$+$};
  \node[box] (xo) at (0,-4.2) {$x_{l+1}$};
  \node[op] (plus) at (2.5,-0.85) {$+$};
  \node[box] (emb) at (5.8,0) {embedding $x_0$};
  \node[box, fill=cXR!15] (nrm) at (5.8,-0.85) {$\beta_l\,\hat{x}_0,\;\; \hat{x}_0=\dfrac{\sg(\lVert x_l\rVert)}{\lVert x_0\rVert}\,x_0$};
  \node[box] (att) at (2.5,-1.75) {LN $\rightarrow$ Attention ($v_l+\lambda_l v_1$)};
  \node[box] (mlp) at (2.5,-2.55) {LN $\rightarrow$ MLP};
  \draw[arr] (xl) -- (res);
  \draw[arr] (0,-0.85) -- (plus);
  \fill (0,-0.85) circle (1.2pt);
  \draw[arr] (emb) -- (nrm);
  \draw[arr] (nrm) -- (plus);
  \draw[arr] (plus) -- node[right, pos=0.4] {$m_l$} (att);
  \draw[arr] (att) -- (mlp);
  \draw[arr] (mlp.south) |- node[pos=0.75, below] {$a_l+h_l$} (res);
  \draw[arr] (res) -- (xo);
  \node[gray, font=\scriptsize, rotate=90] at (-0.35,-2.0) {residual stream (unchanged)};
\end{tikzpicture}
\caption{One block with \xor{}. The block reads $m_l = x_l + \beta_l \hat{x}_0$, where $\hat{x}_0$ is the token embedding rescaled to the norm of the stream (the norm is not differentiated). The residual stream is updated only by the block output, as in a standard Pre-LN Transformer. The attention keeps the value residual of ResFormer.}
\label{fig:method}
\end{figure}
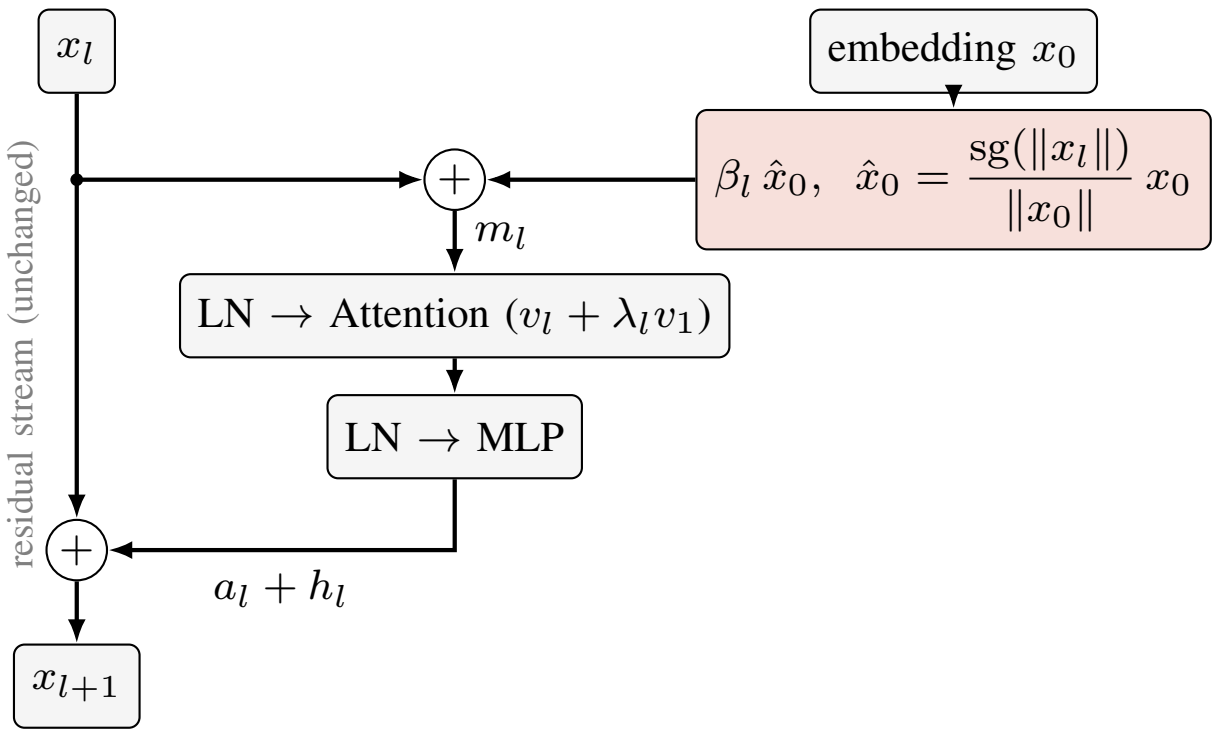

We consider a Pre-LN decoder-only Transformer with $L$ blocks, where $x_0$ is the sum of the token and position embeddings and $x_l$ is the residual stream entering block $l$. ResFormer~\cite{zhou2024value} mixes the values of the first block into those of every later block as $\lambda_{l,1} v_1 + \lambda_{l,2} v_l$, with fixed or learnable weights. We use the learnable form with $\lambda_{l,2}=1$, i.e., the values of block $l\geq1$ are $v_l + \lambda_l v_1$, where $v_1$ are the values of the first block and $\lambda_l$ is a learned scalar initialized at 0.5.

\xor{} changes only the input of each block $l \geq 1$ (Fig.~\ref{fig:method}). For each token, we compute
\begin{equation}
\hat{x}_0 = \frac{\sg(\lVert x_l \rVert)}{\lVert x_0 \rVert}\, x_0, \qquad
m_l = x_l + \beta_l\, \hat{x}_0,
\label{eq:x0r}
\end{equation}
where $\sg(\cdot)$ stops the gradient and $\beta_l$ is a learned scalar initialized at $0.1$. The block reads $m_l$ instead of $x_l$:
\begin{align}
a_l &= \mathrm{Attn}\big(\mathrm{LN}(m_l)\big), \\
h_l &= \mathrm{MLP}\big(\mathrm{LN}(m_l + a_l)\big), \\
x_{l+1} &= x_l + a_l + h_l.
\end{align}
Because $\hat{x}_0$ has the same norm as $x_l$, the re-injected embedding keeps a fixed relative weight $\beta_l$ in the block input, regardless of how much the stream has grown with depth. The stream $x_{l+1}$ does not accumulate $\hat{x}_0$; this distinguishes \xor{} from the x0 lambdas, in which $x_0$ is mixed into the stream itself. The method adds one scalar per layer, and its cost comes from a per-token norm and a vector addition.

\textbf{Design choices.} Three choices distinguish \xor{} from simply adding $x_0$ to the stream. (a) The re-injection is read-only: since the stream does not accumulate $\hat{x}_0$, the embedding contributes exactly $\beta_l\hat{x}_0$ to each block input, and it cannot be amplified by later blocks. (b) The rescaling uses the current norm of the stream, so the relative weight of the embedding does not shrink as the stream grows with depth; the norm is detached so that this path does not create gradients on the stream norm. (c) $\beta_l$ starts small (0.1), so the model starts close to the baseline and learns how much of the embedding each layer needs. In Section~\ref{sec:results} we show that the x0 lambdas, which mix $x_0$ into the stream, and a control that re-injects the embedding of another sequence are both worse than \xor{}.

\section{Experimental Protocol}

\textbf{Models and data.} All models follow nanoGPT~\cite{karpathy2022nanogpt}, which implements the GPT-2 architecture~\cite{radford2019language}: Pre-LN, GELU, learned position embeddings, tied input and output embeddings, context of 1024 tokens, and the GPT-2 tokenizer; we disable the biases, an option of nanoGPT. We train on FineWeb-Edu~\cite{penedo2024fineweb} and report the loss on 9000 held-out sequences. Table~\ref{tab:setup} lists the configurations. The 24-layer models are trained with about 5 tokens per parameter, and each 48-layer model uses the same tokens as its 24-layer counterpart of the same width.

\textbf{Optimization.} We use AdamW~\cite{loshchilov2019decoupled} with $(\beta_1,\beta_2)=(0.9,0.95)$, weight decay 0.1, batches of 262{,}144 tokens, linear warmup over 2\% of the steps and cosine decay to 10\% of the peak learning rate, bf16 and \texttt{torch.compile}. Scalar parameters ($\lambda_l$, $\beta_l$) use 50$\times$ the learning rate and no weight decay.

\textbf{Compared models.} The baseline is ResFormer~\cite{zhou2024value}, which is itself stronger than a plain Pre-LN Transformer in our setting (3.67 vs.\ 3.87 nats at 102M). The proposed model is ResFormer + \xor{}. At 102M we also compare with a variant of the x0 lambdas of~\cite{jordan2024modded,karpathy2025nanochat}, $x \leftarrow \lambda_r x + \lambda_0 x_0$ before each block, which in our implementation uses the unnormalized embedding and $(\lambda_r,\lambda_0)$ initialized at $(1, 0.1)$, whereas the original implementations normalize $x_0$ and use other initial values; we also compare with a control that re-injects the embedding of a different sequence of the batch.

\textbf{Stability measures.} We sweep the peak learning rate for both models in four configurations and compare each model at its own best learning rate. We log the gradient norm every 25 steps and count as a \emph{spike} any value above 1.5 after the first 100 steps; in runs without loss spikes, the gradient norm stays below 1.3. To complement the loss, we evaluate HellaSwag~\cite{zellers2019hellaswag} and compare paired predictions with the McNemar test~\cite{mcnemar1947note}. The protocol, hypotheses, and decision criteria were registered before training, and every later change was documented with its date and reason; the learning-rate and depth sweeps were added after the first results, with their predictions registered before each run.

\textbf{Evaluation and hardware.} HellaSwag is evaluated on the 10{,}042 examples of the validation split of its public release, scoring each of the four endings by the mean loss of its tokens (normalized accuracy). The ablations of Section~\ref{sec:results} use 256 validation sequences. All models were trained on two NVIDIA RTX PRO 6000 GPUs, often with several runs per GPU, so all comparisons are made at equal training tokens and throughput is compared only between runs under the same conditions. Code, training logs, the pre-registration, and the log of deviations will be made publicly available.

\begin{table}[t]
\centering
\caption{Configurations. $L$: layers; $d$: width; $n_h$: heads.}
\label{tab:setup}
\setlength{\tabcolsep}{3.5pt}
\resizebox{\columnwidth}{!}{%
\begin{tabular}{lrrrll}
\toprule
Config. & $L$ & $d$/$n_h$ & Params & Tokens & Learning rates (seeds) \\
\midrule
24L-512 & 24 & 512/8 & 102M & 0.5B & 5e-4 to 4e-3 (2); 1e-3 (5) \\
48L-512 & 48 & 512/8 & 177M & 0.5B & 5e-4, 1e-3, 2e-3 (1--3) \\
24L-1024 & 24 & 1024/16 & 355M & 2B & 6e-4 to 2e-3 (1--2) \\
48L-1024 & 48 & 1024/16 & 657M & 2B & 6e-4, 1.5e-3 (1) \\
24L-768 & 24 & 768/12 & 209M & 1.05B & 7.5e-4 (2) \\
24L-1536 & 24 & 1536/24 & 758M & 3.8B & 4.5e-4 (2) \\
\bottomrule
\end{tabular}}
\end{table}

\section{Results and Discussion}\label{sec:results}

\subsection{\xor{} widens the range of stable learning rates}

\begin{figure*}[t]
\centering
\begin{tikzpicture}
\begin{groupplot}[
  group style={group size=4 by 1, horizontal sep=11mm},
  width=0.27\textwidth, height=0.21\textwidth,
  xmode=log, log basis x=10,
  xlabel={peak learning rate},
  tick label style={font=\scriptsize}, label style={font=\scriptsize}, title style={font=\footnotesize},
  grid=major, grid style={gray!20},
  every axis plot/.append style={mark size=1.6pt, line width=0.9pt},
  xticklabel style={/pgf/number format/fixed},
  log ticks with fixed point,
  ]
\nextgroupplot[title={(a) 24L-512 (102M)}, ylabel={validation loss}, xtick={5e-4,1e-3,2e-3,4e-3}, xticklabels={5e-4,1e-3,2e-3,4e-3}]
  \addplot[cRF, mark=o] coordinates {(5e-4,3.8265) (1e-3,3.6730) (2e-3,3.9932) (3e-3,4.0948) (4e-3,4.0338)};
  \addplot[cXR, mark=square*] coordinates {(5e-4,3.7849) (1e-3,3.5980) (2e-3,3.5250) (3e-3,3.5160) (4e-3,3.6012)};
\nextgroupplot[title={(b) 48L-512 (177M)}, xtick={5e-4,1e-3,2e-3}, xticklabels={5e-4,1e-3,2e-3}]
  \addplot[cRF, mark=o] coordinates {(5e-4,3.7450) (1e-3,3.7658) (2e-3,3.7836)};
  \addplot[cXR, mark=square*] coordinates {(5e-4,3.7045) (1e-3,3.5467) (2e-3,3.4555)};
\nextgroupplot[title={(c) 24L-1024 (355M)}, xtick={6e-4,9e-4,1.5e-3,2e-3}, xticklabels={6e-4,9e-4,1.5e-3,2e-3}, legend style={font=\scriptsize, at={(0.5,0.97)}, anchor=north}, legend columns=1]
  \addplot[cRF, mark=o] coordinates {(6e-4,3.0598) (9e-4,3.0412) (1.5e-3,3.0587) (2e-3,3.0957)};
  \addplot[cXR, mark=square*] coordinates {(6e-4,3.0673) (9e-4,3.0422) (1.5e-3,3.0388) (2e-3,3.0434)};
  \legend{ResFormer, ResFormer + \xor{}}
\nextgroupplot[title={(d) 48L-1024 (657M)}, xtick={6e-4,1.5e-3}, xticklabels={6e-4,1.5e-3}, xmin=5e-4, xmax=1.8e-3]
  \addplot[cRF, mark=o] coordinates {(6e-4,2.9950) (1.5e-3,3.0123)};
  \addplot[cXR, mark=square*] coordinates {(6e-4,2.9948) (1.5e-3,2.9867)};
\end{groupplot}
\end{tikzpicture}
\caption{Final validation loss as a function of the peak learning rate, averaged over the available seeds (Table~\ref{tab:setup}). In all four configurations, the best learning rate of \xor{} is higher than that of the baseline, and the gap between the two models grows as the learning rate increases beyond the baseline optimum.}
\label{fig:lr}
\end{figure*}
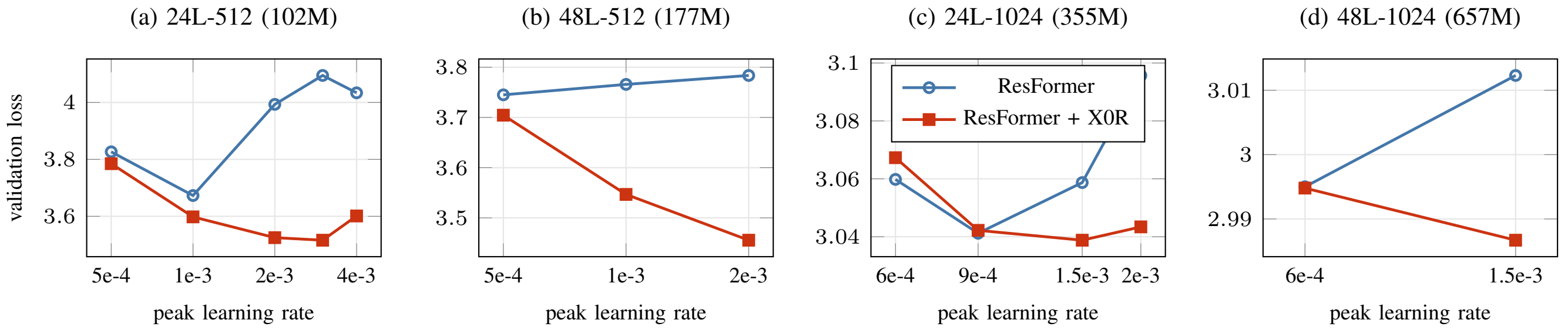

Fig.~\ref{fig:lr} shows the final loss of both models over the learning-rate grids. The same pattern appears in all four configurations. The baseline reaches its best loss at a moderate learning rate and degrades above it, while \xor{} keeps improving, or degrades much more slowly, as the learning rate grows. As a result, the best learning rate of \xor{} is higher in every configuration: 3e-3 vs.\ 1e-3 (24L-512), at least 2e-3 vs.\ 5e-4 (48L-512), 1.5e-3 vs.\ 9e-4 (24L-1024), and 1.5e-3 vs.\ 6e-4 (48L-1024). In 24L-1024, the difference between the models changes sign along the grid, from $+0.008$ at 6e-4 to $-0.052$ at 2e-3. Following~\cite{wortsman2024small}, we summarize this with the learning-rate sensitivity, i.e., the mean gap between the loss at each learning rate of the grid and the best loss of the same model. In the two grids that bracket the optimum of both models, \xor{} reduces the sensitivity from 0.251 to 0.089 nats (24L-512) and from 0.023 to 0.009 nats (24L-1024). The cap at the initial loss used in~\cite{wortsman2024small} never applies to our runs. We do not compute it for the 48-layer grids, since their largest learning rate is still the best one for \xor{}.

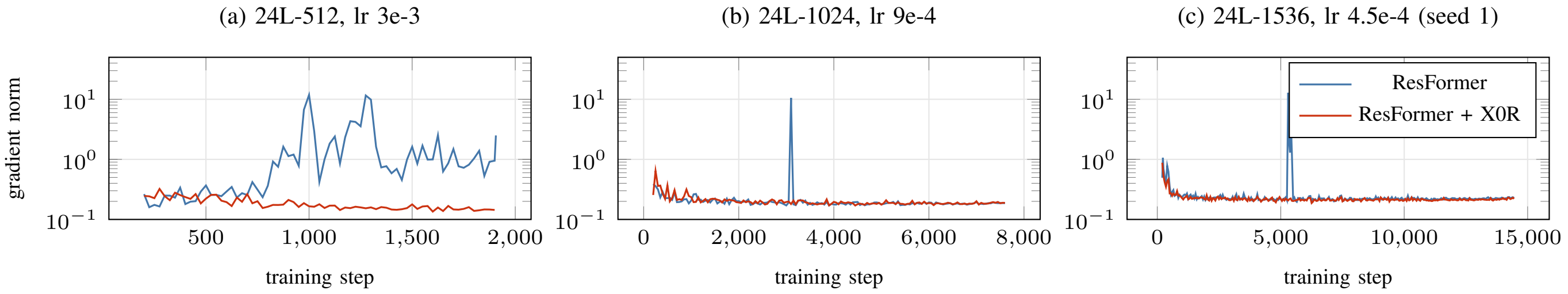
\begin{figure*}[t]
\centering
\begin{tikzpicture}
\begin{groupplot}[
  group style={group size=3 by 1, horizontal sep=10mm},
  width=0.355\textwidth, height=0.19\textwidth,
  ymode=log, xlabel={training step},
  tick label style={font=\scriptsize}, label style={font=\scriptsize}, title style={font=\footnotesize},
  grid=major, grid style={gray!20}, no marks, every axis plot/.append style={line width=0.6pt},
  restrict x to domain=200:100000, ymin=0.1, ymax=50,
  scaled x ticks=false, xticklabel style={/pgf/number format/fixed},
  ]
\nextgroupplot[title={(a) 24L-512, lr 3e-3}, ylabel={gradient norm}]
  \addplot[cRF] table[x=step, y=gnorm] {data/rf_100m_lr3e-3.dat};
  \addplot[cXR] table[x=step, y=gnorm] {data/ra_100m_lr3e-3.dat};
\nextgroupplot[title={(b) 24L-1024, lr 9e-4}]
  \addplot[cRF] table[x=step, y=gnorm] {data/rf_355m_lr9e-4.dat};
  \addplot[cXR] table[x=step, y=gnorm] {data/ra_355m_lr9e-4.dat};
\nextgroupplot[title={(c) 24L-1536, lr 4.5e-4 (seed 1)}, legend style={font=\scriptsize, at={(0.97,0.97)}, anchor=north east}]
  \addplot[cRF] table[x=step, y=gnorm] {data/rf_760m.dat};
  \addplot[cXR] table[x=step, y=gnorm] {data/ra_760m.dat};
  \legend{ResFormer, ResFormer + \xor{}}
\end{groupplot}
\end{tikzpicture}
\caption{Gradient norm during training (log scale; first 200 steps omitted). (a) At a high learning rate, the baseline has repeated spikes and ends 0.59 nats above \xor{}. (b) At its own best learning rate, the baseline has an isolated spike (10.6) and recovers. (c) Even at the default learning rate of the largest model, the baseline shows spikes up to 12.9, which are absent with \xor{}.}
\label{fig:gnorm}
\end{figure*}

The gradient norm explains this behavior (Fig.~\ref{fig:gnorm}). Considering all runs of the study (all scales, learning rates, and depths), 10 of the 33 baseline runs have at least one spike, and 7 of them exceed 5. With \xor{}, only 2 of 38 runs have spikes: one at the highest learning rate of the grid (4e-3 in 24L-512, maximum 4.9) and one isolated value of 7.4 in 48L-1024 at 1.5e-3, a run in which the baseline reached 73. At 24L-512 with learning rate 2e-3 or above, every baseline run but one has repeated spikes and ends 0.29--0.65 nats above \xor{}. The spikes are not restricted to aggressive settings: at 758M parameters, with the learning rate fixed before the experiments, the baseline showed spikes in both seeds (1.6 and 12.9), while \xor{} stayed below 1.3. Similar instabilities are commonly controlled with techniques such as query-key normalization~\cite{dehghani2023scaling}; here, the only change between the two models is the re-injected embedding.

\subsection{\xor{} keeps the residual stream from blowing up}

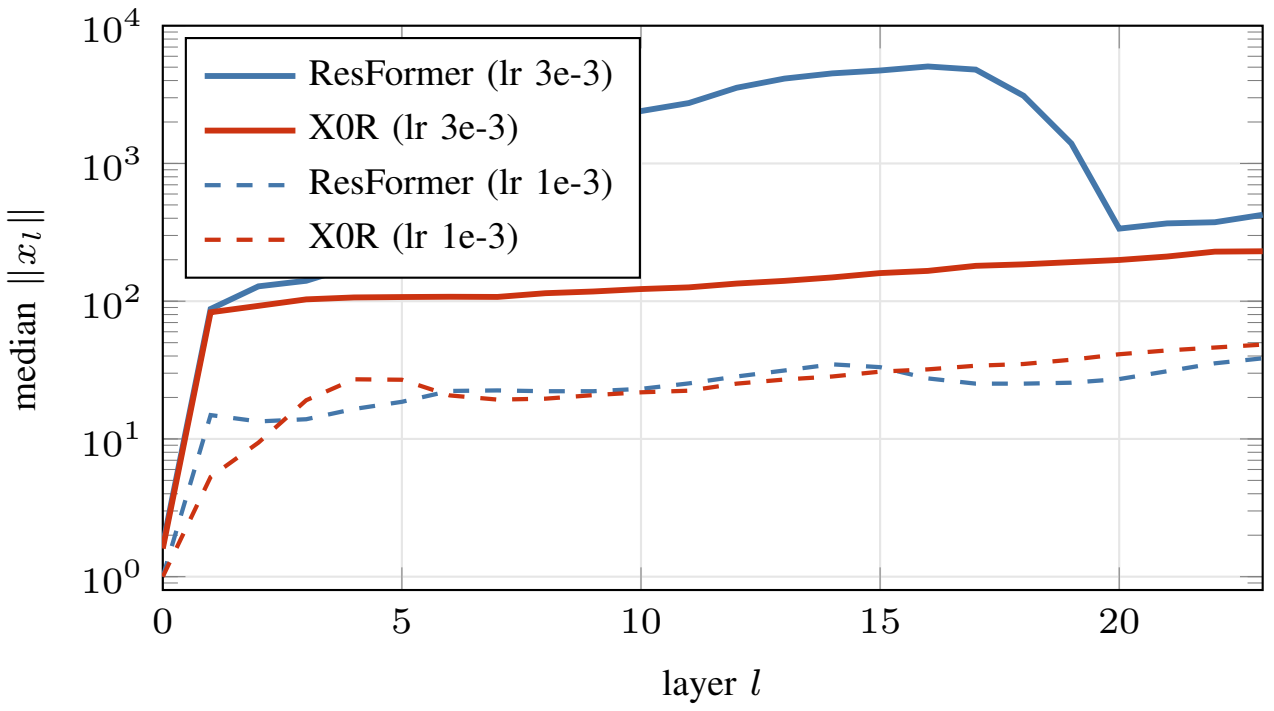
\begin{figure}[t]
\centering
\begin{tikzpicture}
\begin{axis}[
  width=\columnwidth, height=0.6\columnwidth,
  ymode=log, xlabel={layer $l$}, ylabel={median $\lVert x_l \rVert$},
  xmin=0, xmax=23, ymin=0.8, ymax=10000,
  tick label style={font=\scriptsize}, label style={font=\scriptsize},
  grid=major, grid style={gray!20}, no marks,
  legend style={font=\scriptsize, at={(0.02,0.98)}, anchor=north west, cells={anchor=west}},
  ]
\addplot[cRF, line width=1.1pt] coordinates {(0,1.7) (1,87.8) (2,128.2) (3,140.7) (4,180.2) (5,367.3) (6,637.4) (7,1112.6) (8,1553.2) (9,1931.0) (10,2401.2) (11,2744.8) (12,3544.7) (13,4131.7) (14,4508.3) (15,4730.4) (16,5059.3) (17,4801.1) (18,3101.7) (19,1395.5) (20,336.4) (21,367.2) (22,374.4) (23,423.9)};
\addplot[cXR, line width=1.1pt] coordinates {(0,1.6) (1,83.1) (2,92.5) (3,103.1) (4,106.5) (5,107.2) (6,107.7) (7,107.4) (8,114.3) (9,117.6) (10,122.5) (11,126.0) (12,134.3) (13,140.5) (14,148.8) (15,160.0) (16,166.0) (17,180.6) (18,185.2) (19,192.2) (20,199.2) (21,211.0) (22,229.0) (23,230.4)};
\addplot[cRF, dashed, line width=0.8pt] coordinates {(0,1.0) (1,14.9) (2,13.4) (3,13.9) (4,16.5) (5,18.6) (6,22.3) (7,22.5) (8,22.2) (9,22.2) (10,23.1) (11,25.3) (12,28.4) (13,31.4) (14,34.8) (15,33.2) (16,27.5) (17,25.2) (18,25.2) (19,25.6) (20,27.2) (21,31.0) (22,35.4) (23,38.5)};
\addplot[cXR, dashed, line width=0.8pt] coordinates {(0,1.0) (1,5.3) (2,9.4) (3,19.1) (4,27.1) (5,26.9) (6,20.7) (7,19.3) (8,19.6) (9,20.8) (10,21.8) (11,22.4) (12,25.2) (13,27.0) (14,28.4) (15,30.8) (16,32.0) (17,34.0) (18,35.0) (19,37.6) (20,41.2) (21,43.9) (22,46.1) (23,48.4)};
\legend{ResFormer (lr 3e-3), \xor{} (lr 3e-3), ResFormer (lr 1e-3), \xor{} (lr 1e-3)}
\end{axis}
\end{tikzpicture}
\caption{Median norm of the residual stream entering each layer, measured on validation sequences at the end of training (24L-512, seed 0; log scale). At lr 1e-3, both models grow smoothly. At lr 3e-3, the stream of the baseline reaches 5{,}059 in the middle layers, 30$\times$ the value of \xor{} at the same layer.}
\label{fig:xnorm}
\end{figure}

To see where the instability appears inside the network, we measured, at the end of training, the median norm of the residual stream entering each layer on validation sequences (Fig.~\ref{fig:xnorm}). At the default learning rate, both models have similar profiles, growing from 1 to about 40--50 across the 24 layers. At lr 3e-3, the stream of the baseline grows by more than an order of magnitude in the middle layers, reaching 5{,}059 at layer 16, and then shrinks again in the last layers. With \xor{}, the stream grows smoothly up to 230. The same pattern holds across the whole 24L-512 sweep: the maximum stream norm of the baseline reaches 1{,}602--6{,}892 in the five runs with spikes, against 111 in the only run at lr $\geq$ 2e-3 without spikes. With \xor{}, it stays between 133 and 359, except for 949 in the single run with spikes (lr 4e-3).

These measurements connect the spikes to an uncontrolled growth of the stream in the middle of the network. Our interpretation is that, when the stream becomes much larger than the embeddings, the information about the current token becomes a small fraction of what each block reads, and the blocks must amplify their outputs to keep making progress. In \xor{}, \eqref{eq:x0r} restores this information with a relative weight $\beta_l$ at every layer, regardless of the stream norm. This is consistent with the link between the scale of embeddings and loss spikes reported in~\cite{takase2023spike}. We note that Fig.~\ref{fig:xnorm} shows a correlation measured at the end of training, not a controlled test of this mechanism.

\subsection{When does stability turn into a lower loss?}

\begin{table}[t]
\centering
\caption{Best loss of each model over its own learning-rate grid. $\Delta$ = \xor{} $-$ ResFormer (negative favors \xor{}); per-seed values in parentheses.}
\label{tab:best}
\setlength{\tabcolsep}{3pt}
\resizebox{\columnwidth}{!}{%
\begin{tabular}{lcccc}
\toprule
Config. & ResFormer (lr) & \xor{} (lr) & $\Delta$ & Seeds \\
\midrule
24L-512 & 3.673 (1e-3) & 3.516 (3e-3) & $-0.157$ ($-0.186$, $-0.128$) & 2 \\
48L-512 & 3.745 (5e-4) & 3.456 (2e-3) & $\mathbf{-0.290}$ ($-0.280$, $-0.307$, $-0.282$) & 3 \\
24L-1024 & 3.041 (9e-4) & 3.039 (1.5e-3) & $-0.002$ ($-0.001$, $-0.003$) & 2 \\
48L-1024 & 2.995 (6e-4) & 2.987 (1.5e-3) & $-0.008$ & 1 \\
\bottomrule
\end{tabular}}
\end{table}

A wider stable range does not always lead to a lower loss. Table~\ref{tab:best} compares each model at its own best learning rate. In the narrow models ($d=512$), \xor{} is much better: $-0.157$ nats with 24 layers and $-0.290$ nats with 48 layers, with very low variation across seeds (3 of 3 seeds between $-0.280$ and $-0.307$). In these models, the baseline does not benefit from higher learning rates, and with 48 layers it is even worse than with 24 layers (3.745 vs.\ 3.673), while \xor{} improves with depth (3.456 vs.\ 3.516). In the wider models ($d=1024$), the best losses are almost the same: $-0.002$ with 24 layers (two seeds) and $-0.008$ with 48 layers (one seed).

Our reading is that \xor{} improves the final loss when the baseline is limited by instability. In narrow and deep models, the baseline cannot use the learning rates that would be best for this budget, and \xor{} recovers this loss. In wider models trained with tuned learning rates, the baseline already trains smoothly near its optimum, so the extra stability brings little benefit in loss, although it still allows a higher learning rate without degradation (Fig.~\ref{fig:lr}c--d).

\subsection{Effect of depth}

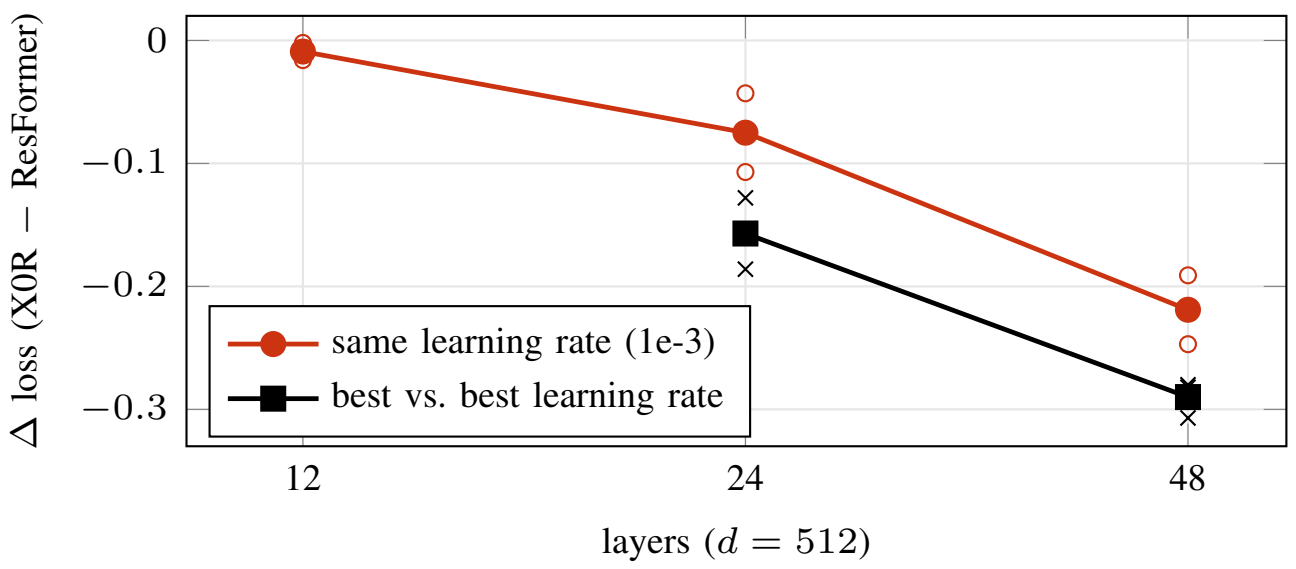
\begin{figure}[t]
\centering
\begin{tikzpicture}
\begin{axis}[
  width=\columnwidth, height=0.5\columnwidth,
  xmode=log, log basis x=2, xtick={12,24,48}, xticklabels={12,24,48},
  xmin=10, xmax=56, ymin=-0.33, ymax=0.02,
  xlabel={layers ($d=512$)}, ylabel={$\Delta$ loss (\xor{} $-$ ResFormer)},
  tick label style={font=\scriptsize}, label style={font=\scriptsize},
  grid=major, grid style={gray!20},
  legend style={font=\scriptsize, at={(0.02,0.02)}, anchor=south west, cells={anchor=west}},
  ]
\addplot[cXR, mark=*, line width=0.9pt] coordinates {(12,-0.009) (24,-0.075) (48,-0.219)};
\addplot[black, mark=square*, line width=0.9pt] coordinates {(24,-0.157) (48,-0.290)};
\addplot[cXR, only marks, mark=o, mark size=1.5pt, forget plot] coordinates {(12,-0.002) (12,-0.016) (24,-0.107) (24,-0.043) (48,-0.247) (48,-0.191)};
\addplot[black, only marks, mark=x, mark size=2pt, forget plot] coordinates {(24,-0.186) (24,-0.128) (48,-0.280) (48,-0.307) (48,-0.282)};
\legend{same learning rate (1e-3), best vs.\ best learning rate}
\end{axis}
\end{tikzpicture}
\caption{Difference in final loss as a function of depth for narrow models ($d=512$, 0.5B tokens). Lines connect the means; open symbols are individual seeds.}
\label{fig:depth}
\end{figure}

Fig.~\ref{fig:depth} isolates the effect of depth at a fixed width of 512. At the same learning rate (1e-3), the gap grows from $-0.009$ with 12 layers to $-0.075$ with 24 and $-0.219$ with 48 layers, in all seeds. The baseline gets worse when going from 24 to 48 layers (3.673 to 3.766), while \xor{} improves (3.598 to 3.547); comparing each model at its best learning rate, the gap reaches $-0.290$. Unlike the high-learning-rate runs, however, the 48-layer baseline shows no gradient-norm spikes (maximum 0.83) and its stream norm stays moderate (at most 56 at 1e-3 and 163 at 2e-3). Thus, in deep and narrow models, the difficulty of the baseline is not visible as spikes: it appears as the inability to benefit from additional depth and from higher learning rates. \xor{} removes this difficulty, but its cause may differ from the instability observed at high learning rates, and we leave its characterization for future work. At width 1024, doubling the depth improves both models, and the gap stays small (Table~\ref{tab:best}).

\subsection{Fixed learning rate across scales}

\begin{table}[t]
\centering
\caption{24-layer models at the learning rate fixed before the experiments. Loss is the mean over seeds; HellaSwag $\Delta$ in percentage points with McNemar $p$-values per seed.}
\label{tab:scale}
\setlength{\tabcolsep}{3pt}
\resizebox{\columnwidth}{!}{%
\begin{tabular}{lcccc}
\toprule
Params (lr) & ResFormer & \xor{} & $\Delta$ loss & HellaSwag $\Delta$ ($p$) \\
\midrule
102M (1e-3) & 3.672 & 3.602 & $-0.070$ (5/5) & n.s. ($p_{\text{agg}}=0.35$) \\
209M (7.5e-4) & 3.290 & 3.286 & $-0.004$ (2/2) & n.s. \\
355M (6e-4) & 3.060 & 3.067 & $+0.008$ (0/2) & n.s. \\
758M (4.5e-4) & 2.863 & 2.842 & $-0.021$ (2/2) & $+0.91$ (0.002), $+0.81$ (0.004) \\
\bottomrule
\end{tabular}}
\end{table}

Table~\ref{tab:scale} reports the 24-layer models at the learning rate defined before the experiments, identical for both models. The results follow the same pattern. At 102M, \xor{} is better in 5 of 5 seeds ($-0.070$) and reduces the standard deviation across seeds from 0.027 to 0.006. It also reaches the final loss of the baseline with 69--84\% of the training tokens. At 209M and 355M, where the baseline has no spikes, the difference is close to zero; at 355M, it is slightly positive, and this pre-registered comparison did not meet our success criterion. At 758M, where the baseline had spikes, \xor{} is better in both seeds, reaches the final loss of the baseline with about 85\% of the tokens, and improves HellaSwag accuracy by 0.8--0.9 points ($p<0.005$). Since the learning rates of this table were not tuned, and the best learning rate of \xor{} is higher in all sweeps, these comparisons tend to favor the baseline.

\begin{table}[t]
\centering
\caption{Component analysis at 102M (24L-512, lr 1e-3). Mean $\pm$ standard deviation over seeds; the last column counts the seeds that beat ResFormer.}
\label{tab:components}
\setlength{\tabcolsep}{3pt}
\resizebox{\columnwidth}{!}{%
\begin{tabular}{lccc}
\toprule
Model & Loss & Seeds & Beats ResFormer \\
\midrule
Pre-LN Transformer & 3.875 $\pm$ 0.095 & 3 & 0/3 \\
Pre-LN + \xor{} (no value residual) & 3.698 & 1 & -- \\
ResFormer (baseline) & 3.672 $\pm$ 0.027 & 5 & -- \\
ResFormer + x0 lambdas (variant) & 3.636 $\pm$ 0.010 & 5 & 4/5 \\
ResFormer + \xor{}, embedding of another sequence & 3.667 $\pm$ 0.013 & 5 & 2/5 \\
ResFormer + \xor{}, last 3 layers only & 3.615 $\pm$ 0.009 & 3 & 3/3 \\
\textbf{ResFormer + \xor{}} & \textbf{3.602 $\pm$ 0.006} & 5 & \textbf{5/5} \\
\bottomrule
\end{tabular}}
\end{table}

Table~\ref{tab:components} analyzes the components of \xor{} at 102M. \xor{} is better than the x0 lambdas ($-0.034$, 5 of 5 seeds) and than the control that re-injects the embedding of another sequence of the batch ($-0.066$, 5 of 5 seeds), which shows that the gain depends on the identity of the current token and not only on adding a vector of the right norm. In the 48-layer narrow model, \xor{} is also better than the x0 lambdas at both learning rates tested ($-0.094$ and $-0.103$). Applying \xor{} only to the last three layers already captures most of the gain ($-0.057$), and \xor{} also improves a plain Pre-LN Transformer ($-0.109$ in the single seed tested), which suggests that its effect does not depend on the value residual. The variation across seeds also follows the stability pattern: it is largest for the plain Pre-LN model (0.095), intermediate for ResFormer (0.027), and smallest for \xor{} (0.006). The throughput cost of \xor{} is 2--5\% at 102M and 1\% at 758M.

\subsection{Where is the re-injection used?}

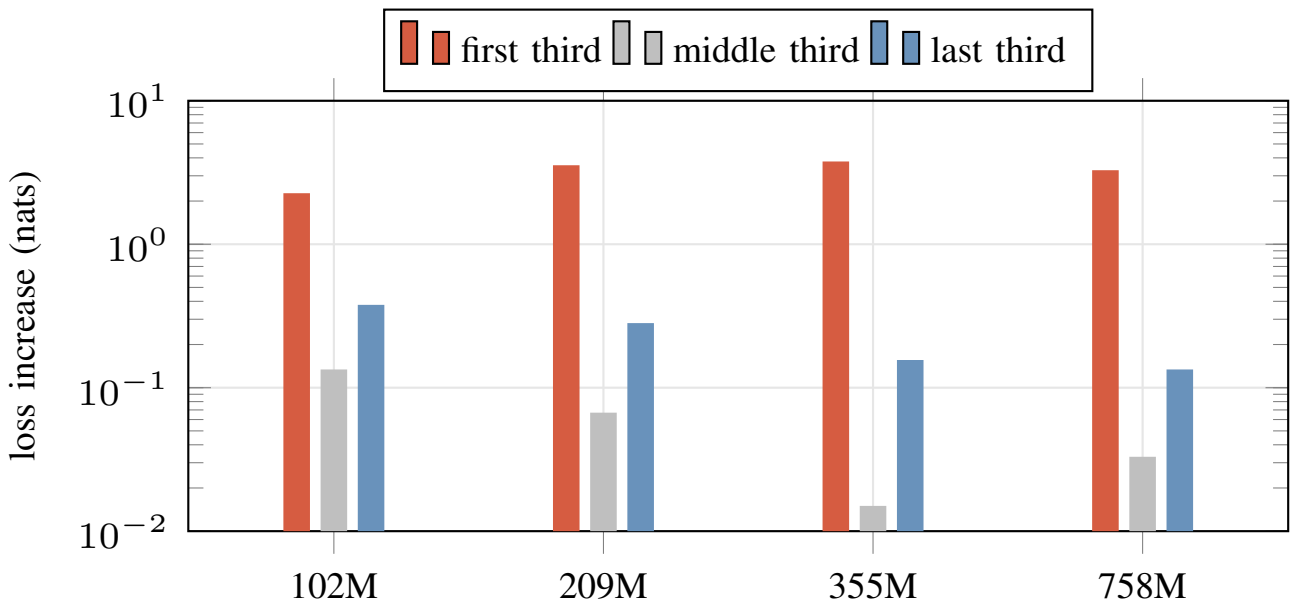
\begin{figure}[t]
\centering
\begin{tikzpicture}
\begin{axis}[
  ybar, bar width=5pt, width=\columnwidth, height=0.5\columnwidth,
  ymode=log, ymin=0.01, ymax=10, log origin=infty,
  symbolic x coords={102M,209M,355M,758M}, xtick=data,
  ylabel={loss increase (nats)},
  tick label style={font=\scriptsize}, label style={font=\scriptsize},
  grid=major, grid style={gray!20}, enlarge x limits=0.18,
  legend style={font=\scriptsize, at={(0.5,1.02)}, anchor=south, legend columns=3},
  ]
\addplot[fill=cXR!80, draw=none] coordinates {(102M,2.268) (209M,3.553) (355M,3.775) (758M,3.281)};
\addplot[fill=gray!50, draw=none] coordinates {(102M,0.134) (209M,0.067) (355M,0.015) (758M,0.033)};
\addplot[fill=cRF!80, draw=none] coordinates {(102M,0.378) (209M,0.282) (355M,0.156) (758M,0.134)};
\legend{first third, middle third, last third}
\end{axis}
\end{tikzpicture}
\caption{Increase in validation loss when $\beta_l$ is set to zero in one third of the layers of trained \xor{} models (24 layers; mean over 5 seeds at 102M and 2 seeds otherwise; log scale).}
\label{fig:ablation}
\end{figure}

To see where the models use the re-injected embedding, we set $\beta_l=0$ in one third of the layers of trained models and measure the increase in validation loss (Fig.~\ref{fig:ablation}). Removing it from the first third increases the loss by 2.3--3.8 nats at all scales, and removing it from the last third increases it by 0.13--0.38 nats, while the middle third costs only 0.015--0.13 nats, less in wider models. The learned $\beta_l$ is also larger in the first and last layers than in the middle ones, where it stays close to or below its initial value. Thus, the trained models rely on the embedding mostly when they build their first representations and when they prepare the output. Linear probes show that the current token remains decodable with at least 87\% accuracy in all layers of both models, at all scales. With the logit lens, \xor{} approaches its final loss in earlier layers than the baseline only at 102M and 209M (layers 19 vs.\ 23 and 18 vs.\ 23), not at 355M or 758M, so we find no consistent change in how the prediction is formed. Together with Fig.~\ref{fig:xnorm}, this suggests that the re-injection acts as an anchor to the input tokens in the regions of the network where the representation changes the most.

\subsection{Practical implications}

First, since the final loss of \xor{} is much less sensitive to the learning rate, a learning rate chosen too high is far less harmful, which reduces the cost of tuning; in configurations where the baseline is limited by instability, \xor{} also allows the use of learning rates that improve the final loss. Second, \xor{} reduces the variation across seeds, which makes comparisons between small models more reliable. Third, the cost is small: one scalar per layer and 1--5\% of throughput. On the other hand, when the baseline is well tuned and already trains smoothly, \xor{} should not be expected to improve the final loss, and its value lies in the margin of stability it adds.

\section{Limitations}

\textbf{Pre-registered outcomes.} Before training, we registered eight hypotheses and a decision rule. The gain at 102M (5 of 5 seeds), the advantage over the x0 lambdas, the dependence on the identity of the current token, and the robustness to learning rates of 5e-4 and 2e-3 were confirmed. The reproduction of an earlier result on a different GPU passed only under a criterion revised after the fact. The hypothesis that the gain would persist at larger scale was not confirmed: the comparison at 355M with the default learning rate was negative, and the run with 4$\times$ more tokens was not carried out. The hypothesis that \xor{} changes how much the stream carries the current token in the middle layers was confirmed only at 102M. Under our decision rule, the pre-registered study concludes that there is a real gain at small scale; the stability analysis was developed afterwards, with its own predictions registered before each run. Two of them failed: that \xor{} at its best learning rate would beat the best baseline at 355M by more than 0.02 nats (Table~\ref{tab:best}), and that a 48-layer baseline at width 1024 would not improve over its 24-layer counterpart.

\textbf{Scope.} Our experiments are limited to models of up to 760M parameters and 3.8B tokens, and the configurations above 102M have one or two seeds per learning rate. We did not compare \xor{} with other stabilizers, such as query-key normalization~\cite{dehghani2023scaling} or the z-loss~\cite{chowdhery2023palm}, nor test whether they can be combined; this is the most important open question for practical use. The baseline follows GPT-2 (LayerNorm, GELU, learned positions) rather than more recent designs. Finally, the narrow and wide configurations also differ in the number of training tokens, so we cannot fully separate the effect of width from the effect of the training budget.

\section{Conclusion}

We introduced \xor{}, which adds the token embedding, rescaled to the norm of the residual stream, to the input of every Transformer block without changing the stream. Combined with value residual learning, \xor{} widens the range of stable learning rates in all configurations we tested: the best learning rate moves 1.7--4$\times$ higher, gradient-norm spikes almost disappear, and the residual stream no longer blows up in the middle layers. When the baseline is limited by instability, as in deep and narrow models or at high learning rates, this stability turns into large improvements in the final loss, up to $-0.29$ nats; when the baseline already trains smoothly at its own optimum, both models reach similar losses. Future work will compare and combine \xor{} with other stabilizers, extend the evaluation to larger models and longer training, and test the hypothesis that the normalization of the re-injected embedding is responsible for the stability.

\section*{Acknowledgments}
Parts of the writing and analysis of this work were assisted by Claude~\cite{anthropic2026claude}, and all content was reviewed by the authors.

\bibliographystyle{IEEEtran}
\bibliography{refs}

\end{document}